\documentclass[journal]{IEEEtran}

\usepackage{cite}
\usepackage{amsmath}
\usepackage{amssymb}
\usepackage{array}
\usepackage{graphicx}
\usepackage{booktabs}
\usepackage{siunitx}
\usepackage{tabularx}
\usepackage{multirow}
\usepackage{colortbl}
\usepackage{xcolor}
\usepackage{tikz}
\usepackage{pgfplots}
\usepackage[percent]{overpic}
\newcommand{\panel}[1]{{\footnotesize\textbf{#1}}}

\newcommand{\resUSMK}{5.30}
\newcommand{\resUciSMK}{5.16--5.45}
\newcommand{\resESMK}{5.69}
\newcommand{\resEciSMK}{5.61--5.78}
\newcommand{\resEtaSMK}{0.93}
\newcommand{\resEtaciSMK}{0.90--0.96}
\newcommand{\resBendSMK}{4}
\newcommand{\resTwistSMK}{1}

\newcommand{\resNSMK}{350}
\newcommand{\resUSHB}{1.96}
\newcommand{\resUciSHB}{1.33--2.53}
\newcommand{\resESHB}{2.66}
\newcommand{\resEciSHB}{2.61--2.70}
\newcommand{\resEtaSHB}{0.74}
\newcommand{\resEtaciSHB}{0.50--0.95}
\newcommand{\resBendSHB}{212}
\newcommand{\resTwistSHB}{26}

\newcommand{\resNSHB}{92}
\newcommand{\resUSHT}{1.65}
\newcommand{\resUciSHT}{1.30--2.01}
\newcommand{\resESHT}{2.13}
\newcommand{\resEciSHT}{2.10--2.17}
\newcommand{\resEtaSHT}{0.78}
\newcommand{\resEtaciSHT}{0.61--0.94}
\newcommand{\resBendSHT}{131}
\newcommand{\resTwistSHT}{90}
\newcommand{\resUtSHT}{0.29}
\newcommand{\resNSHT}{68}
\newcommand{\resUSNB}{0.086}
\newcommand{\resUciSNB}{0.076--0.095}
\newcommand{\resESNB}{0.29}
\newcommand{\resEciSNB}{0.28--0.29}
\newcommand{\resEtaSNB}{0.30}
\newcommand{\resEtaciSNB}{0.26--0.33}
\newcommand{\resBendSNB}{44}
\newcommand{\resTwistSNB}{1}

\newcommand{\resNSNB}{$-$9}
\newcommand{\resUSNT}{0.23}
\newcommand{\resUciSNT}{0.22--0.24}
\newcommand{\resESNT}{1.50}
\newcommand{\resEciSNT}{1.47--1.52}
\newcommand{\resEtaSNT}{0.15}
\newcommand{\resEtaciSNT}{0.14--0.16}
\newcommand{\resBendSNT}{10}
\newcommand{\resTwistSNT}{94}
\newcommand{\resUtSNT}{0.23}
\newcommand{\resNSNT}{$-$6}
\newcommand{\resULHB}{3.42}
\newcommand{\resUciLHB}{2.76--4.11}
\newcommand{\resELHB}{5.62}
\newcommand{\resEciLHB}{5.49--5.76}
\newcommand{\resEtaLHB}{0.61}
\newcommand{\resEtaciLHB}{0.49--0.73}
\newcommand{\resBendLHB}{79}
\newcommand{\resTwistLHB}{0}

\newcommand{\resNLHB}{182}
\newcommand{\resULHT}{2.60}
\newcommand{\resUciLHT}{2.23--2.97}
\newcommand{\resELHT}{5.28}
\newcommand{\resEciLHT}{5.14--5.42}
\newcommand{\resEtaLHT}{0.49}
\newcommand{\resEtaciLHT}{0.42--0.56}
\newcommand{\resBendLHT}{65}
\newcommand{\resTwistLHT}{39}
\newcommand{\resUtLHT}{0.70}
\newcommand{\resNLHT}{122}
\newcommand{\resULNB}{0.18}
\newcommand{\resUciLNB}{0.11--0.24}
\newcommand{\resELNB}{0.80}
\newcommand{\resEciLNB}{0.77--0.82}
\newcommand{\resEtaLNB}{0.22}
\newcommand{\resEtaciLNB}{0.14--0.30}
\newcommand{\resBendLNB}{28}
\newcommand{\resTwistLNB}{5}

\newcommand{\resNLNB}{$-$48}
\newcommand{\resULNT}{0.83}
\newcommand{\resUciLNT}{0.76--0.89}
\newcommand{\resELNT}{2.38}
\newcommand{\resEciLNT}{2.31--2.46}
\newcommand{\resEtaLNT}{0.35}
\newcommand{\resEtaciLNT}{0.32--0.38}
\newcommand{\resBendLNT}{6}
\newcommand{\resTwistLNT}{75}
\newcommand{\resUtLNT}{0.60}
\newcommand{\resNLNT}{$-$31}
\newcommand{\resRUSB}{23}
\newcommand{\resRUciSB}{15--31}
\newcommand{\resREtaSB}{2.5}
\newcommand{\resREtaciSB}{1.6--3.3}
\newcommand{\resRUST}{7.2}
\newcommand{\resRUciST}{5.8--8.5}
\newcommand{\resREtaST}{5.1}
\newcommand{\resREtaciST}{4.1--6.0}
\newcommand{\resRUtST}{1.2}
\newcommand{\resRUtciST}{1.2--1.3}
\newcommand{\resRULB}{19}
\newcommand{\resRUciLB}{12--34}
\newcommand{\resREtaLB}{2.7}
\newcommand{\resREtaciLB}{1.7--4.7}
\newcommand{\resRULT}{3.2}
\newcommand{\resRUciLT}{2.6--3.7}
\newcommand{\resREtaLT}{1.4}
\newcommand{\resREtaciLT}{1.2--1.7}
\newcommand{\resRUtLT}{1.2}
\newcommand{\resRUtciLT}{1.1--1.3}
\newcommand{\resEtaMKmin}{0.40}
\newcommand{\resEtaMKmax}{0.85}
\newcommand{\resREtaMKHB}{0.79}
\newcommand{\resREtaMKciHB}{0.53--1.03}
\newcommand{\resREtaMKHT}{0.83}
\newcommand{\resREtaMKciHT}{0.65--1.01}

\pgfplotsset{compat=1.18}

\graphicspath{{./images/}{./figures/}}
\begin{document}

\title{Amplifying Work Capacity in Bending and Twisting Soft Fabric Actuators
via McKibben-Type Braiding}

\author{Tuo~Liu
        and~Jonathan~Realmuto%
\thanks{This work was supported by A Foundation Building Strength and by the
  National Science Foundation under Award No. CMMI-2221315. T. Liu and J.
  Realmuto are with the Department of Mechanical Engineering, University of
  California, Riverside, CA 92521 USA (e-mail: jrealmut@ucr.edu). Code:
  \texttt{https://github.com/jonreal/soft-pose/tree/v0.1.0}}}%

\maketitle

\begin{abstract}

Fabric bending and twisting actuators rely on a strain-limiting layer that
resists extension but contributes no mechanical work. We replace this layer
with a McKibben-type braid that contracts under pressure while the opposing
elastic layer extends, and build hyper-bending and hyper-twisting actuators on
this principle. To compare actuators with different deformation modes, we
introduce a strain-screw energy framework. The deformable segment is modeled as
a constant-strain rod, and the work capacity, the releasable mechanical energy,
is the pairing of the blocked wrench with the difference between the strain
screws of the held and free states. Its ratio to the fluid energy of the
enclosed gas is the efficiency, with a classic McKibben contractile actuator as
the reference. We tested nine actuators in two sizes and propagated uncertainty
by Monte Carlo analysis. The McKibben efficiency rose with pressure, from
\resEtaMKmin{} at 69~kPa to \resEtaSMK{} at 345~kPa. At the highest pressure
the braided actuators released \resRUSB$\times$ (small) and \resRULB$\times$
(large) the energy of conventional bending actuators, and \resRUST$\times$ and
\resRULT$\times$ that of conventional twisting actuators, with higher
efficiency in all four pairs. Because the braid adds contraction and not twist,
the hyper-twisting actuators did not twist more than the conventional ones;
their energy gain came from added contraction and bending.

\end{abstract}


\IEEEpeerreviewmaketitle

\section{Introduction} \label{sec:intro}

Soft robotics has emerged as a promising approach for generating compliant and
adaptable motion in robotic systems. Among various actuation technologies,
McKibben-style pneumatic actuators are widely adopted due to their structural
simplicity and high axial force output. However, their predominantly linear
contraction limits directional control and restricts their ability to generate
complex, multi-directional motions. To overcome this limitation, researchers
have developed alternative design strategies to manipulate actuator endpoint
motion, including tailoring fiber angles \cite{connolly2015mechanical},
modifying internal geometries \cite{yang2016buckling}, and incorporating
anisotropic or fabric-based materials such as knitted or stretchable textiles
\cite{realmuto2019robotic, elmoughni2021machine}.

Soft pneumatic actuators play a central role in wearable and assistive robotic
systems due to their inherent compliance, lightweight construction, and high
power-to-weight ratio \cite{trimmer2013soft, rus2015design,
realmuto2022assisting}. With the growing adoption of wearable robots in
real-world applications \cite{torricelli2020benchmarking}, these actuators have
become a primary driving mechanism, offering adaptability and enhanced safety
compared to rigid actuation systems. However, their mechanical output is
fundamentally constrained by internal pressure, which places an upper bound on
achievable mechanical work \cite{boyraz2018overview}. Increasing operating
pressure is often impractical due to material limits, safety concerns, and
efficiency losses—particularly in human-interactive applications. One critical
aspect remains underexplored: maximizing the overall performance of pneumatic
actuators. This challenge extends beyond optimizing power-to-weight ratio and
instead focuses on increasing total mechanical work output, enabling actuators
to deliver greater useful energy while maintaining safe operating conditions.

Despite their widespread use, soft pneumatic actuators present persistent
challenges in modeling and performance evaluation due to their nonlinear
material behavior and continuum deformation characteristics \cite{s22124532}.
Recent reviews have demonstrated that actuator design, fabrication methods, and
measurement strategies strongly influence actuation performance and
controllability, while also highlighting ongoing challenges in achieving
high-performance and versatile motion under bounded pressure levels
\cite{LIU2026117326}. Furthermore, traditional motion metrics—such as endpoint
force, torque, or linear displacement—often fail to capture the holistic
mechanical output of highly articulated or continuum soft actuators. This
limitation motivates the need for more rigorous frameworks capable of
quantifying total actuator work across complex deformation fields
\cite{renda2018dynamic,trivedi2008soft}.

\begin{figure*}[!t]
  \centering
  \begin{minipage}[t]{0.35\textwidth}
    \vspace{0pt}
    \centering
    \begin{overpic}[width=\linewidth]{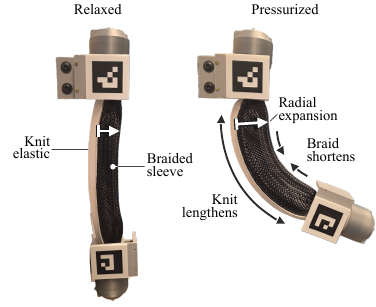}
      \put(1,77){\panel{a}}
      \put(49,77){\panel{b}}
    \end{overpic}
  \end{minipage}
  \hfill
  \begin{minipage}[t]{0.63\textwidth}
    \vspace{0pt}
    \centering
    \begin{overpic}[width=\linewidth]{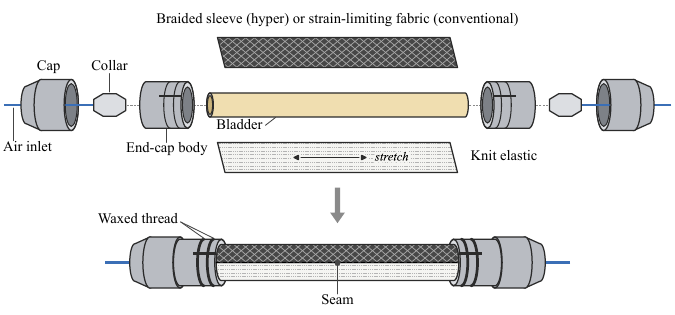}
      \put(0,43){\panel{c}}
    \end{overpic}
  \end{minipage}
  \caption{Working principle and assembly of the hyper-bending actuator.
    \textbf{a} Relaxed state. \textbf{b} Pressurized state: the braided nylon
    sleeve expands radially and contracts along its length while the knit
    elastic layer extends, so the actuator bends toward the braided side.
    \textbf{c} Exploded view (top) and assembled actuator (bottom). A bladder
    is enclosed by two fabric layers: a knit elastic layer and either a braided
    sleeve (hyper actuators) or a strain-limiting fabric (conventional
  actuators). The layers are sewn together along a seam. Each end has a collar,
an air inlet, and an end cap, secured with waxed thread tied in double
constrictor knots.} \label{fig:screwcal}
  \label{fig:assemble}
\end{figure*}

In parallel with actuator design challenges, quantifying mechanical work
remains particularly difficult for bending pneumatic actuators. Prior work has
shown that actuator-specific analytical models can accurately relate
pressure–volume work to mechanical output for prescribed geometries, such as
pneumatic interference actuators with fixed torque–angle relationships
\cite{nesler2018initial}, and fiber-reinforced actuators that extend and twist
about their axis \cite{bishopmoser2013force, bruder2018force}. However, these
formulations are inherently tied to the assumed geometry and deformation mode,
limiting their applicability to general bending or continuum actuators with
fully three-dimensional motion. For linear McKibben actuators, mechanical work
can be computed directly from measured force and axial displacement, enabling
straightforward comparison across designs and with the fluid energy supplied
\cite{meller2014reconsidering}. In contrast, bending actuators undergo large,
spatially distributed deformations in which local motion is strongly coupled
along the structure and cannot be represented by a single displacement or joint
coordinate. As a result, many studies report only endpoint forces, torques, or
qualitative performance metrics, complicating fair comparison across actuator
geometries and motion types \cite{8665323, YANG2019526}. Metrics proposed for
rotational soft actuators likewise use static torque rather than work
\cite{rupert2021performance}. Recent work has begun to address this limitation
by introducing dimensional analysis frameworks that enable scalable,
geometry-invariant comparison of force and torque outputs for soft inflatable
fabric actuators \cite{simatos2025introducing}. While such approaches advance
standardization of actuator performance, they do not directly resolve how total
mechanical work should be consistently computed for bending actuators
undergoing large, distributed three-dimensional deformations.

Among the diverse motions enabled by soft robotic systems, bending and twisting
is particularly important due to its ability to emulate human joint-like
movement. Representative examples include a passive rehabilitation actuator
developed by Sepehri \cite{sepehri2024soft} and a robotic arm proposed by Zuo
\cite{zuo2025umarm}, which employs a series of linear McKibben actuators to
achieve arm-like bending. Common fabrication approaches for bending pneumatic
actuators include 3D printing, mold injection to produce asymmetric chamber
expansion \cite{xavier2022soft}, and pattern–seal methods that involve cutting,
sewing, or sealing fabric or elastomer sheets around an internal bladder
\cite{cappello2018exploiting, quevedo2023design, natividad2017hybrid}. While
these designs enable versatile motion, they share a fundamental limitation:
mechanical output is constrained by internal pressure, placing an upper bound
on achievable work output \cite{boyraz2018overview}. Simply increasing internal
pressure is often impractical due to safety constraints, material limits, and
efficiency losses, particularly for wearable and human-interactive systems.
Therefore, improving mechanical output without increasing operating pressure is
a critical design objective \cite{kalita2022pamreview, xavier2022soft}.

As summarized in Table~\ref{tab:mechanism_comparison}, conventional pneumatic
bending and twisting actuators share a common mechanism regardless of material
or fabrication route: an inflating chamber expands against a passive opposing
element that resists deformation, and the resulting asymmetry produces the
desired motion. Elastomeric pneu-nets \cite{ilievski2011soft} and fabric-based
benders \cite{cappello2018exploiting, quevedo2023design, natividad2017hybrid}
realize this with an inextensible strain-limiting layer, while fiber-reinforced
designs \cite{connolly2015mechanical} instead program the direction of
expansion using passive helical fibers. Earlier fabric bending and twisting actuators
\cite{realmuto2019robotic, liu2024modular} follow the same principle. In every
case the opposing element only resists deformation; it does not itself
contribute mechanical work. In contrast, the proposed design replaces the
passive strain-limiting side with a McKibben-type braided layer that expands
radially and thereby shortens, while the opposing elastic layer lengthens. This
opposed contraction--expansion mechanism enables both sides of the actuator
structure to contribute to mechanical output, producing bending and twisting
motion with amplified mechanical work. The working principle is shown in
Fig.~\ref{fig:screwcal}.

To compare actuators whose motions differ in kind, we introduce a strain-screw
energy framework. The deformable segment between the end caps is modeled as a
constant-strain rod, and the releasable mechanical energy is the pairing of the
blocked wrench with the difference between the strain screws of the held and
free states. Its ratio to the fluid energy of the enclosed gas gives an
efficiency, referenced to a McKibben actuator, for which the two energies are
ideally equal.

Experiments on nine actuators in two sizes show that, at the highest test
pressure, the braided actuators release \resRULB--\resRUSB{} times the energy
of conventional bending actuators and \resRULT--\resRUST{} times that of
conventional twisting actuators, with uncertainty propagated by Monte Carlo
analysis.

\begin{table}[t]
\centering
\caption{Mechanism-level comparison with representative pneumatic actuator approaches.}
\label{tab:mechanism_comparison}
\footnotesize
\setlength{\tabcolsep}{2.5pt}
\renewcommand{\arraystretch}{1.25}

\begin{tabular}{
    >{\raggedright\arraybackslash}p{0.25\columnwidth}
    >{\raggedright\arraybackslash}p{0.21\columnwidth}
    >{\raggedright\arraybackslash}p{0.27\columnwidth}
    >{\raggedright\arraybackslash}p{0.19\columnwidth}
}
\toprule
\textbf{Approach} & \textbf{Opposing element} & \textbf{Mechanism} & \textbf{Output} \\
\midrule

Pneu-net (elastomeric) \cite{ilievski2011soft}
& Passive strain-limiting layer
& Chamber expansion against constraint
& Bending \\

\midrule

Fabric bender \cite{cappello2018exploiting, quevedo2023design, natividad2017hybrid}
& Passive strain-limiting layer
& Anisotropic expansion against constraint
& Bending \\

\midrule

Fiber-reinforced \cite{connolly2015mechanical}
& Passive helical fibers
& Programmed anisotropic constraint
& Bending / twisting \\

\midrule

Fabric bender / twister \cite{realmuto2019robotic, liu2024modular}
& Passive strain-limiting layer
& Anisotropic expansion against constraint
& Bending / twisting \\

\midrule

\textbf{This work}
& \textbf{Contractile McKibben braid}
& \textbf{Opposed contraction--expansion}
& \textbf{Amplified bending / twisting} \\

\bottomrule
\end{tabular}
\end{table}

\section{Actuator Design}\label{sec:design}

\subsection{Working Principle}\label{sec:principle}

Each actuator is a silicone bladder inside a sleeve of two fabric layers sewn
together (Fig.~\ref{fig:assemble}\textbf{c}). One layer is a knit elastic
fabric that stretches mainly along one direction. In a \emph{conventional}
actuator \cite{realmuto2019robotic, liu2024modular} the other layer is a
strain-limiting fabric. In a \emph{hyper} actuator it is a braided sleeve.

Under pressure the knit layer lengthens. The strain-limiting fabric only keeps
its length. The braid expands radially and shortens, as in a McKibben actuator
\cite{ChouHannaford1996, Tondu2012}, so the two sides of a hyper actuator work
in opposition (Fig.~\ref{fig:screwcal}\textbf{a},~\textbf{b}).

The orientation of the knit sets the motion. For bending, its stretch direction
is aligned along the longitudinal axis of the actuator. For twisting, it is
inclined to the axis by approximately 30$^\circ$. The twist therefore comes
from the knit layer alone; the braid adds contraction, not twist.

We built five designs: hyper-bending (HB), hyper-twisting (HT), conventional
bending (CB), conventional twisting (CT), and a McKibben (MK) actuator, a
bladder in a braided sleeve, which serves as the efficiency reference
(Sec.~\ref{sec:mk}).

\subsection{Fabrication}\label{sec:fabrication}

The two layers are sewn into a sleeve and the bladder is inserted
(Fig.~\ref{fig:assemble}\textbf{c}). Each end cap has a body, a collar, and a
cap. The bladder passes through the body and is pulled over the collar, and the
cap presses it against the collar to seal. The cap and collar have openings for
air. The sleeve end sits inside the end-cap body, and waxed thread is tied
around the body in a double constrictor knot.

\section{Strain-Screw Energy Framework}\label{sec:framework}

\begin{figure*}[!t]
  \centering
  \begin{overpic}[width=\textwidth]{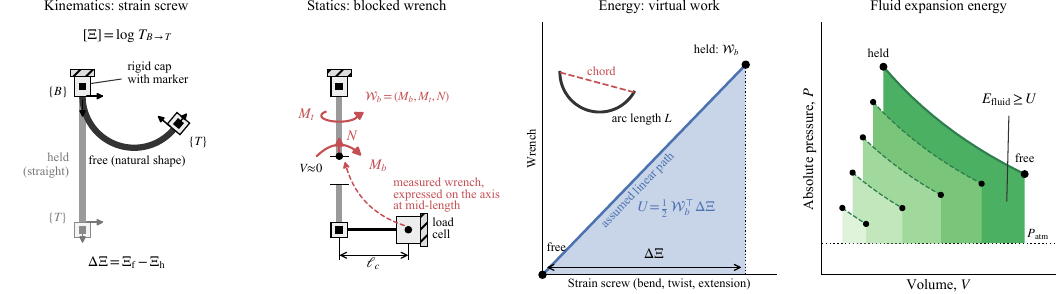}
    \put(0,26){\panel{a}}
    \put(24.9,26){\panel{b}}
    \put(49.6,26){\panel{c}}
    \put(75.6,26){\panel{d}}
  \end{overpic}
  \caption{Strain-screw rod model (schematic). \textbf{a}~The deformable
    segment between the rigid end caps is modeled as a uniform rod; its held
    and free shapes are described by the strain screw $[\Xi]=\log T_{B\to T}$ of
    the base-to-tip transform. \textbf{b}~The wrench is measured at the load
    cell, offset $\ell_c$ from the rod axis, and expressed on the axis at
    mid-length, giving the blocked wrench $\mathcal{W}_b=(M_b,M_t,N)$ with
    negligible shear. \textbf{c}~Along an assumed linear path in strain
    coordinates, the releasable energy is the triangle
    $U=\tfrac12\mathcal{W}_b^{\top}\Delta\Xi$; inset: arc length differs from
    the tip chord. \textbf{d}~Isothermal expansion energy of the enclosed gas
    at each pressure level, an upper bound on $U$.}
  \label{fig:strain}
\end{figure*}

We compare actuators through two energies evaluated at each pressure level: the
work capacity $U$, the mechanical energy that the actuator can release in
moving from a blocked to an unloaded configuration, and the fluid energy $E$
that the enclosed gas makes available over the same change. Their ratio $\eta =
U/E$ is the efficiency. $U$ is the virtual work of the blocked wrench
integrated over the release; a constant-strain rod supplies the generalized
coordinate~\cite{renda2018dynamic}. Both energies are defined from end-point
measurements only and this definition covers generalized motions including
contracting, bending, and twisting actuators. Fig.~\ref{fig:strain} summarizes
the construction.

\subsection{Held and Free States}\label{sec:states}

At each pressure level the actuator is observed in two static states. In the
\emph{held} state (subscript~$\mathrm{h}$) the tip is fixed to a load cell with
the actuator straight; it is pressurized and restrained, and the load cell
records the blocked wrench. In the \emph{free} state (subscript~$\mathrm{f}$)
the tip is released and the actuator takes its unloaded shape with the same
enclosed gas. The held state has wrench without displacement; the free state
has displacement without wrench.

\subsection{Frames and End Poses}\label{sec:frames}

Only the segment between the rigid end caps deforms. We attach frame $\{B\}$ to
its base end and frame $\{T\}$ to its tip end, both centered on the actuator
axis (Fig.~\ref{fig:strain}\textbf{a}); $\{T\}$ moves with the tip. The pose of
$\{T\}$ in $\{B\}$ is $T_{B\to T} \in SE(3)$, and $T_{\mathrm{h}}$ and
$T_{\mathrm{f}}$ are its values in the held and free states. The orientation of
$\{T\}$ is set parallel to $\{B\}$ in the held state. Letters in braces name
frames; the subscripts $\mathrm{h}$ and $\mathrm{f}$ name the state.
Section~\ref{sec:pose} describes how $T_{B\to T}$ is measured.

\subsection{Strain Screw}\label{sec:strainscrew}

We model the deformable segment as one constant-strain section of a Cosserat
rod~\cite{renda2018dynamic}; only its kinematics are used. Its section frames
are
\begin{equation}
  T(\sigma) = \exp\!\big(\sigma\,[\Xi]\big), \qquad \sigma \in [0,1],
  \label{eq:rod}
\end{equation}
where $\sigma$ is the normalized arc coordinate, $[\,\cdot\,]$ maps $\mathbb{R}^6$ to $se(3)$~\cite{lynch2017modern}, and $T(1) = T_{B\to T}$. Hence
\begin{equation}
  [\Xi] = \log T_{B\to T}, \qquad \Xi = \begin{bmatrix} \boldsymbol{\phi} \\ \boldsymbol{\rho} \end{bmatrix},
  \label{eq:Xi}
\end{equation}
which we call the \emph{strain screw}: the strain of the rod integrated over
its length. In the notation of~\cite{lynch2017modern}, $\Xi$ is the exponential
coordinate vector $\mathcal{S}\theta$ of $T_{B\to T}$: with $\theta$ the angle
of rotation, $\hat{\boldsymbol{\omega}}$ its unit axis, and $\mathcal{S} =
(\hat{\boldsymbol{\omega}}, \mathbf{v})$ the screw axis, $\boldsymbol{\phi} =
\hat{\boldsymbol{\omega}}\theta$ and $\boldsymbol{\rho} = \mathbf{v}\theta$.
The rotational part $\boldsymbol{\phi}$ (rad) contains the total bend and twist
angles. The translational part $\boldsymbol{\rho}$ (m) is the integrated linear
strain; $\|\boldsymbol{\rho}\|$ is the arc length of the rod, which differs
from the tip chord when the rod is curved (Fig.~\ref{fig:strain}\textbf{c},
inset). $\Xi$ has the same components in $\{B\}$ and $\{T\}$. The rod is the
constant-strain equivalent of the measured end poses.

In the held state the rod is straight, so
\begin{equation}
  [\Xi_{\mathrm{h}}] = \log T_{\mathrm{h}}, \qquad \Xi_{\mathrm{h}} = \begin{bmatrix} \mathbf{0} \\ L\,\mathbf{a} \end{bmatrix},
  \label{eq:Xih}
\end{equation}
with $L$ the held length of the deformable segment and $\mathbf{a}$ the unit
vector along its axis.

The principal logarithm returns $\|\boldsymbol{\phi}\| \le \pi$. The small
hyper actuators exceed this at the highest pressures, so for the free state we
take $\boldsymbol{\phi}_{\mathrm{f}} = (\theta + 2\pi
k)\,\hat{\boldsymbol{\omega}}$, with $\theta \le \pi$ the principal angle and
the integer $k$ chosen so that $\Xi_{\mathrm{f}}$ varies continuously with
pressure from the unpressurized state; $\boldsymbol{\rho}_{\mathrm{f}}$ is
evaluated on the same branch.

\subsection{Strain-Screw Difference}\label{sec:dXi}

The deformation released between the two states is the difference of their strain screws,
\begin{equation}
  \Delta\Xi = \Xi_{\mathrm{f}} - \Xi_{\mathrm{h}}
            = \begin{bmatrix} \boldsymbol{\phi}_{\mathrm{f}} \\ \boldsymbol{\rho}_{\mathrm{f}} - L\,\mathbf{a} \end{bmatrix}.
  \label{eq:dXi}
\end{equation}
$\Delta\Xi$ describes the change in shape of the whole segment relative to its
fixed base. In general $[\Delta\Xi] \neq \log\!\big(T_{\mathrm{h}}^{-1}
T_{\mathrm{f}}\big)$, the screw displacement of the tip; the two coincide only
when $[\Xi_{\mathrm{h}}]$ and $[\Xi_{\mathrm{f}}]$ commute, as in pure axial
contraction.

\subsection{Blocked Wrench}\label{sec:wrench}
The load cell reports the wrench $\mathcal{W}_S = [\mathbf{m}_S^{\top}\;\,
\mathbf{f}_S^{\top}]^{\top}$ that the held actuator exerts on it, in the sensor
frame $\{S\}$. The held rod is straight and loaded only at its ends, so every
section carries this same wrench. Expressed in the frame of the section at
$\sigma$, written $\mathcal{W}(\sigma)$, its moment varies linearly along the
rod, so its mean over the sections is its value at mid-length. We therefore
express it in a frame $\{M\}$ at mid-length of the rod, parallel to $\{B\}$
(Fig.~\ref{fig:strain}\textbf{b}):

\begin{equation}
  \mathcal{W}_b = \begin{bmatrix} \mathbf{m} \\ \mathbf{f} \end{bmatrix} = [\mathrm{Ad}_{T_{SM}}]^{\top}\, \mathcal{W}_S ,
  \label{eq:Wb}
\end{equation}
with $T_{SM}$ the pose of $\{M\}$ in $\{S\}$ and $[\mathrm{Ad}_T]$ the adjoint
map~\cite{lynch2017modern}. $T_{SM}$ contains the orientation $R_{BS}$ of
$\{S\}$ in $\{B\}$ and the offset $\ell_c$ between the sensor origin and the
actuator axis, along the sensor tool axis (Fig.~\ref{fig:strain}\textbf{b}). A
straight rod that bends uniformly turns its tip about the mid-length point, so
the moment about that point pairs with the bend angle.

$\mathcal{W}_b$ is ordered to pair with $\Xi$ in \eqref{eq:Xi}. Its principal
components are the twisting moment $M_t = \mathbf{m}\cdot\mathbf{a}$, the
bending moment $M_b = \|\mathbf{m} - M_t\,\mathbf{a}\|$, and the axial force $N
= -\mathbf{f}\cdot\mathbf{a}$, positive when the actuator pulls its ends
together.

\subsection{Virtual Work and Releasable Mechanical Energy}\label{sec:U}

Let the restraint at the tip yield slightly, so that the strain screw changes
by $d\Xi$ (a virtual displacement of the generalized coordinate). Every section
of the rod then strains by $d\Xi\,d\sigma$, and the work the actuator does on
the restraint is
\[
\int_0^1 \mathcal{W}(\sigma)^{\top} d\Xi\, d\sigma = \bar{\mathcal{W}}^{\top}
d\Xi ,
\]
where $\bar{\mathcal{W}}$ is the section-mean wrench; in the
held state $\bar{\mathcal{W}} = \mathcal{W}_b$. This is the virtual work of the
tip wrench on the tip twist, written in the coordinates $\Xi$: the section-mean
wrench is the generalized force conjugate to the strain
screw~\cite{renda2018dynamic}. This is why the wrench is referred to
mid-length: referring it to the tip omits
$\tfrac{L}{2}(\mathbf{a}\times\mathbf{f})\cdot\boldsymbol{\phi}_{\mathrm{f}}$
from the pairing $\mathcal{W}_b^{\top}\Delta\Xi$, a term that vanishes only
without transverse force.

We assume that as the restraint is relaxed the components of the strain screw
change in proportion from $\Xi_{\mathrm{h}}$ to $\Xi_{\mathrm{f}}$ while the
mean wrench falls linearly from $\mathcal{W}_b$ to zero: $\Xi(\lambda) =
\Xi_{\mathrm{h}} + \lambda\,\Delta\Xi$ and $\bar{\mathcal{W}}(\lambda) =
(1-\lambda)\,\mathcal{W}_b$ for $\lambda \in [0,1]$. The energy released is
then
\begin{equation}
  \begin{aligned}
  U &= \int_0^1 (1-\lambda)\,\mathcal{W}_b^{\top} \Delta\Xi \; d\lambda
     = \tfrac{1}{2}\,\mathcal{W}_b^{\top} \Delta\Xi \\
    &= \tfrac{1}{2}\Big( \mathbf{m}\cdot\boldsymbol{\phi}_{\mathrm{f}} + \mathbf{f}\cdot\big(\boldsymbol{\rho}_{\mathrm{f}} - L\,\mathbf{a}\big) \Big),
  \end{aligned}
  \label{eq:U}
\end{equation}
the triangle in Fig.~\ref{fig:strain}\textbf{c}. This path is a straight line
in the coordinates $\Xi$; the tip does not in general follow a constant screw
axis.

Under this assumption $U$ depends only on the
two end poses and the blocked wrench. It is the area under the load line of the
actuator for that mass of enclosed gas, the counterpart of half the blocked
force times the free stroke of a linear actuator. The pairing in \eqref{eq:U}
is invariant to the choice of frame, but the components of $\mathcal{W}_b$ and
$\Delta\Xi$ are not: placing $\{B\}$ and $\{T\}$ off the axis changes the
moment and force terms and leaves their sum unchanged. We therefore compare
actuators by the total.

\subsection{Fluid Energy and Efficiency}\label{sec:E}

The enclosed gas is the CO$_2$ added, of measured mass $m_{\mathrm{CO_2}}$,
plus the air at atmospheric pressure $P_{\mathrm{atm}}$ that filled the system
volume $V_0$ before pressurization. Treating both as an ideal gas at ambient
temperature $\Theta$,
\begin{equation}
  n R_g \Theta = \frac{m_{\mathrm{CO_2}}}{M_{\mathrm{CO_2}}}\, R_g \Theta + P_{\mathrm{atm}} V_0,
  \label{eq:gas}
\end{equation}
with $M_{\mathrm{CO_2}}$ the molar mass and $R_g$ the gas constant. From the
measured absolute pressures $P_{\mathrm{h}}$ and $P_{\mathrm{f}}$, the gas
volumes are $V_{\mathrm{h}} = nR_g\Theta/P_{\mathrm{h}}$ and $V_{\mathrm{f}} =
nR_g\Theta/P_{\mathrm{f}}$. On release the gas expands from $(P_{\mathrm{h}},
V_{\mathrm{h}})$ to $(P_{\mathrm{f}}, V_{\mathrm{f}})$. The reversible
isothermal work of this expansion, less the work done on the atmosphere, is
\begin{equation}
  E = n R_g \Theta\, \ln\frac{P_{\mathrm{h}}}{P_{\mathrm{f}}} - P_{\mathrm{atm}}\big(V_{\mathrm{f}} - V_{\mathrm{h}}\big),
  \label{eq:E}
\end{equation}
shown in Fig.~\ref{fig:strain}\textbf{d}. $E$ counts only the expansion between
the two states, not the energy spent filling the actuator. It is the most work
the enclosed gas can deliver to the actuator over this change, so $U \le E$
when the sleeve and bladder release no net elastic energy. The efficiency is
\begin{equation}
  \eta = \frac{U}{E}.
  \label{eq:eta}
\end{equation}
It answers one question: of the work the enclosed gas can do in expanding
between the held and free states, how much is released as mechanical work? It
is not a cycle efficiency: the energy to fill the actuator and the exhaust are
excluded. Cycle efficiencies reported for McKibben actuators include the
filling and, for pneumatic operation, the compression of the gas, and are
lower~\cite{meller2014reconsidering}.

\subsection{McKibben Reference Case}\label{sec:mk}

A McKibben actuator is straight in both states, so $\Xi_{\mathrm{f}} = [\mathbf{0}^{\top}\;\, L_{\mathrm{f}}\,\mathbf{a}^{\top}]^{\top}$ and $\mathcal{W}_b = [\mathbf{0}^{\top}\; -N\,\mathbf{a}^{\top}]^{\top}$. Eq.~\eqref{eq:U} reduces to
\begin{equation}
  U = \tfrac{1}{2}\, N\, (L - L_{\mathrm{f}}),
  \label{eq:U_mk}
\end{equation}
the area under a linear force--contraction line. For an ideal McKibben
actuator, virtual work equates the work along the release to the fluid
work~\cite{ChouHannaford1996}, and $U$ is its estimate for a linear
force--contraction line. We therefore use the McKibben actuator as the
reference for $\eta$.

Since $E = \int (P - P_{\mathrm{atm}})\,dV$ over the release, a quasi-static energy balance along the release reads
\begin{equation}
  (P - P_{\mathrm{atm}})\,dV = \bar{\mathcal{W}}^{\top} d\Xi + d\Psi + \delta D,
  \label{eq:vw}
\end{equation}
with $\Psi$ the elastic energy of the bladder and fabric and $\delta D \ge 0$
the frictional loss. With $\Psi$ constant and no friction, \eqref{eq:vw} is the
virtual-work model $\bar{\mathcal{W}} = (P - P_{\mathrm{atm}})\,\partial
V/\partial\Xi$. Its axial component alone is the McKibben force law $N = -(P -
P_{\mathrm{atm}})\,dV/dL$ of Chou and Hannaford~\cite{ChouHannaford1996}; its
bending component alone is the torque--volume relation of the pneumatic
interference actuator~\cite{nesler2018initial}. Both need the volume as a
function of one coordinate. Here all six components are kept and the volume
model is replaced by the measured gas work. Integrated over the release,
\eqref{eq:vw} gives $\eta \approx 1 - (\Delta\Psi + D)/E$: the efficiency is
the share of the gas work not taken up by the elastic layer or by friction.

\subsection{Assumptions}\label{sec:assumptions}

The framework rests on four assumptions.
\begin{enumerate}
  \item \emph{Uniform strain.} Only the end poses are used; the true centerline may depart from the constant-strain rod.
  \item \emph{Linear path.} The factor $\tfrac12$ in \eqref{eq:U} is exact when the wrench falls linearly with the strain screw along the release path; otherwise $U$ scales with the shape of that path.
  \item \emph{Straight held state.} Eqs.~\eqref{eq:Xih} and \eqref{eq:Wb} assume the held actuator is straight and loaded only at its ends.
  \item \emph{Quasi-static, isothermal gas.} Both states are static, and the gas is ideal and at ambient temperature.
\end{enumerate}

\section{Experiments}\label{sec:experiments}

The framework of Sec.~\ref{sec:framework} needs four measurements at each
pressure level: the end poses $T_{\mathrm{h}}$ and $T_{\mathrm{f}}$, the
blocked wrench, the pressures $P_{\mathrm{h}}$ and $P_{\mathrm{f}}$, and the
CO$_2$ mass. This section describes how each is obtained.

\subsection{Actuators and Test Conditions}\label{sec:conditions}

We tested nine actuators in two sizes. The small actuators (bladder radius
4.5~mm) are the hyper-bending (HB), hyper-twisting (HT), conventional bending
(CB), and conventional twisting (CT) designs and a McKibben (MK) reference. The
large actuators (bladder radius 12.7~mm, overall length 210~mm) are HB, HT, CB,
and CT. Small actuators were tested at gauge pressures of 69, 138, 207, 276,
and 345~kPa, and large actuators at 51.7, 68.9, 86.2, 103.4, and 120.7~kPa. One
trial per actuator and pressure is analyzed, giving 45 conditions.

\subsection{Test Rig}\label{sec:experimental_setup}

\begin{figure*}[!t]
\centering

\begin{overpic}[width=0.48\textwidth]{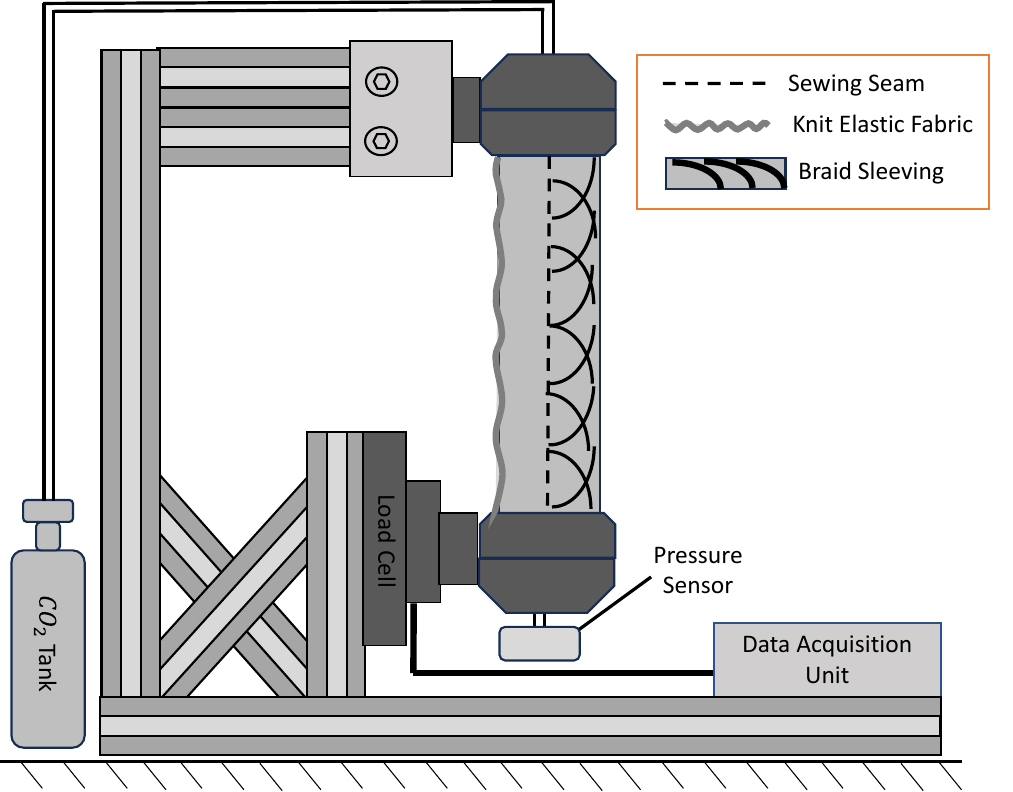}
  \put(0,80){\panel{a}}
\end{overpic}
\hfill
\begin{overpic}[width=0.48\textwidth]{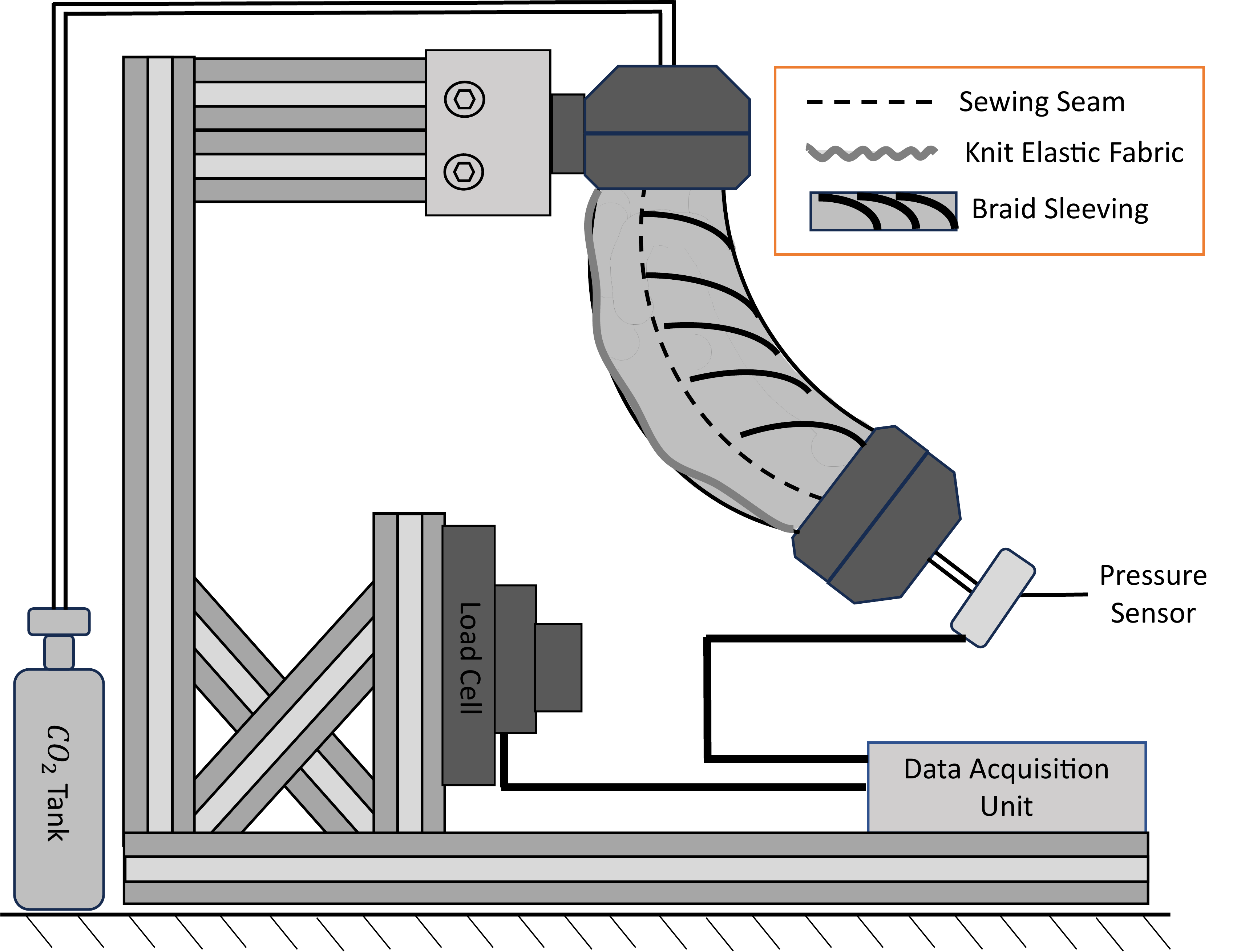}
  \put(0,80){\panel{b}}
\end{overpic}

\caption{Test rig. \textbf{a} Held state: the base cap is clamped to the frame and the tip cap is attached to the load cell. \textbf{b} Free state: the tip cap is released and the actuator takes its unloaded shape. A pressure sensor at the tip cap logs the internal pressure in both states. Cameras and fiducial markers are not shown.}
\label{fig:load_unload}
\end{figure*}

The rig is built on a 60~cm~$\times$~60~cm T-slot frame
(Fig.~\ref{fig:load_unload}). The base cap is clamped to the frame and the
actuator hangs vertically. In the held state the tip cap is attached to a
six-axis load cell (ATI Industrial Automation, Delta) fixed to the frame. In
the free state the tip cap is detached and unconstrained. A BeagleBone-based
pneumatic controller fills the actuator with CO$_2$ to the target pressure; the
supply is then closed, so the gas stays enclosed. A sensor at the tip cap logs
the internal pressure. Two Intel RealSense cameras, about 0.35~m from the
actuator and at different viewing angles, track fiducial markers on the base
and tip caps. A precision balance weighs the CO$_2$ cartridge.

\subsection{Protocol}\label{sec:protocol}

Each actuator and pressure level is measured in one continuous run. Before the
run the actuator is inflated and vented twice, so that it starts from its
nominal shape, and it is then fully vented, so the fill starts from atmospheric
pressure with the bladder relaxed.
\begin{enumerate}
  \item \emph{Fill.} The actuator is inflated to the target pressure in the held state while the pressure and the marker poses are logged. The CO$_2$ cartridge is weighed before and after the fill.
  \item \emph{Blocked wrench.} The load cell is recorded for 12--28~s of the hold.
  \item \emph{Release.} The tip is released, and logging continues until the actuator settles in the free state.
\end{enumerate}
Only static values are taken from each record, so the records need not be
synchronized with one another. The wrench, the poses, the pressures, and the
gas mass all come from the same fill.

\subsection{Pose Measurement}\label{sec:pose}

Each camera detects the 35~mm ArUco markers in its color image and estimates the poses $T_{CM_B}$ and $T_{CM_T}$ of the base and tip markers in its own frame $\{C\}$ by a planar perspective-n-point solution with the factory intrinsics. With $G_B$ and $G_T$ the fixed transforms from each marker to the adjacent end of the deformable segment,
\begin{equation}
  T_{B\to T} = G_B^{-1}\, T_{CM_B}^{-1}\, T_{CM_T}\, G_T .
  \label{eq:TBT}
\end{equation}
Only the relative transform $T_{CM_B}^{-1} T_{CM_T}$ enters, so the camera
poses need not be known. The planar solution is two-fold ambiguous for each
marker. We keep the combination on which the two cameras agree and average the
two estimates. Poses are computed for every frame (30~Hz) without smoothing.

The held and free poses are averages over static windows of the release record:
the 2~s ending 0.5~s before release for $T_{\mathrm{h}}$, and the 2~s from 4 to
6~s after release for $T_{\mathrm{f}}$. Release is detected as the start of the
largest tip motion within 0.5~s. Within each window we take the median position
and the mean rotation.

\begin{figure*}[!t]
  \centering
  \begin{overpic}[width=\textwidth]{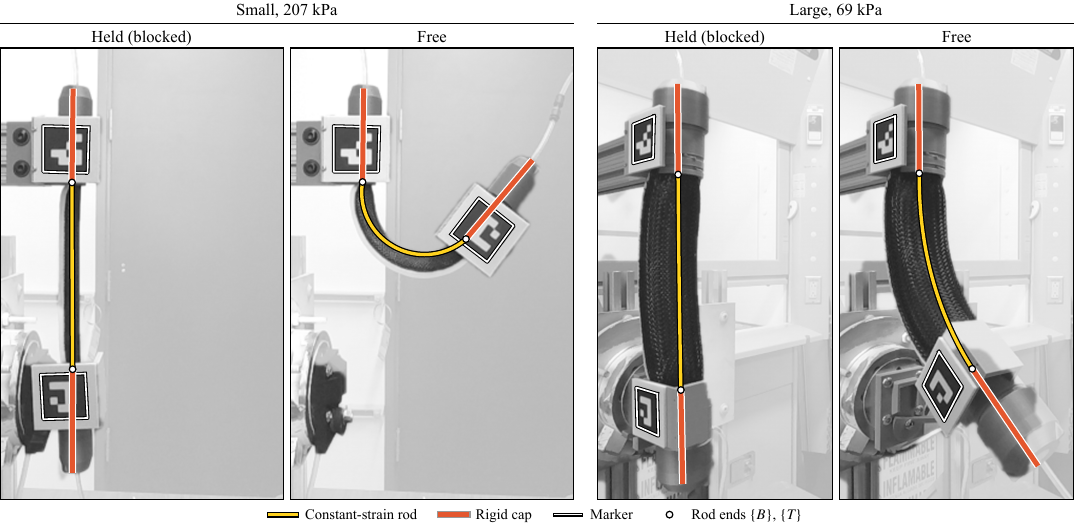}
    \put(1.0,41.8){\panel{a}}
    \put(27.7,41.8){\panel{b}}
    \put(55.9,41.8){\panel{c}}
    \put(78.8,41.8){\panel{d}}
  \end{overpic}
  \caption{Constant-strain rod and rigid caps overlaid on camera frames of the small (\textbf{a},~\textbf{b})
  and large (\textbf{c},~\textbf{d}) hyper-bending actuators, held (\textbf{a},~\textbf{c}) and free (\textbf{b},~\textbf{d}). The rod is the
  constant-strain equivalent between the measured end poses, with the rigid caps removed; it
  is not fitted to the centerline. Background lightened for clarity.}
  \label{fig:overlay}
\end{figure*}

The cap transforms $G_B$ and $G_T$ exclude the rigid caps, so all measured
deformation is assigned to the deformable length. Each contains two lengths:
the depth of the actuator axis below the marker plane, and the axial distance
from the marker center to the end of the rigid cap. The markers are centered on
the axis by design. The depth is taken from the CAD models of the caps. The axial
distances follow from the measured actuator length
(Table~\ref{tab:dimensions}) and the marker spacing in the held state;
Table~\ref{tab:mc_inputs} lists the inputs with their uncertainties. Fig.~\ref{fig:overlay} overlays the resulting rod and caps
on camera frames of the held and free states.

\subsection{Wrench Measurement}\label{sec:wrench_meas}

The load cell is sampled at 1~kHz. Each record is tared against an unloaded
record, converted with the manufacturer's calibration matrix, and low-pass
filtered (first-order Butterworth, 5~Hz). $\mathbf{f}_S$ and $\mathbf{m}_S$ are
the means over the last 2~s of the record, the part closest to the release.

The orientation and offsets of the sensor in $T_{SM}$ of \eqref{eq:Wb} were not measured on the rig. We set them from the recorded data as follows.
\begin{enumerate}
  \item \emph{Tool axis.} Depth images of the held state show that the sensor tool axis, the normal of its mounting face, is perpendicular to the marker normal. The tool axis and the held actuator axis define the plane in which the actuators bend.
  \item \emph{Offset $\ell_c$.} For the small actuators, $\ell_c$ is the value that zeroes the bending moment of the McKibben actuator, which is straight and axially loaded, at all five pressures. No large McKibben actuator was tested, so for the large actuators we add the difference between the large and small caps from their CAD models.
  \item \emph{Rotation about the tool axis.} The load cell is rotated by a few degrees about its tool axis, differently for each mounting. For the McKibben and bending actuators this angle is chosen to zero the force normal to the bending plane. Twisting actuators can produce such a force, so they take the mean angle of the bending actuators of the same size.
  \item \emph{Axial direction.} The axial direction of $\{S\}$ is set parallel to the held axis $\mathbf{a}$.
\end{enumerate}
Table~\ref{tab:mc_inputs} lists the resulting values and their uncertainties. The McKibben bending moment is zero by this construction; its axial force, which carries all of its energy in \eqref{eq:U_mk}, does not depend on $\ell_c$.

\subsection{Gas Measurement}\label{sec:gas_meas}

The CO$_2$ mass $m_{\mathrm{CO_2}}$ is the change in cartridge mass over the
fill. $P_{\mathrm{h}}$ and $P_{\mathrm{f}}$ are the gauge pressures logged over
the 2~s ending 0.5~s before release and from 4 to 6~s after it, when the
actuator has settled, plus $P_{\mathrm{atm}}$. We take $\Theta = 297$~K and
$P_{\mathrm{atm}} = 97.7$~kPa. The system volume $V_0$ in \eqref{eq:gas} is
computed for each actuator from the bladder bore, its length between and inside
the end caps, and the tubing (Table~\ref{tab:dimensions}). The remaining
unmeasured volume and, for the large actuators, the vented shape of the bladder
are carried as ranges (Table~\ref{tab:mc_inputs}).

\begin{table}[t]
\centering
\caption{Measured dimensions of the actuators and their tubing. Length: between the end caps, by tape, $\pm 3$~mm. Each tube length is given for the piece fixed to the actuator and for the total, which adds the rig tubing common to all: 1844~mm of supply line and 43~mm to the pressure sensor.}
\label{tab:dimensions}
\footnotesize
\setlength{\tabcolsep}{4pt}
\begin{tabular}{@{}lccccc@{}}
\toprule
 & Length & \multicolumn{2}{c}{Supply tube (mm)} & \multicolumn{2}{c}{Sensor tube (mm)} \\
\cmidrule(lr){3-4}\cmidrule(l){5-6}
Actuator & (mm) & At actuator & Total & At actuator & Total \\
\midrule
\multicolumn{6}{@{}l}{\emph{Small} (bladder bore 9~mm; 47.5~mm of bladder inside each cap)} \\
HB & 155 & 139 & 1983 & 61 & 104 \\
HT & 140 & 141 & 1985 & 65 & 108 \\
CB & 145 & 151 & 1995 & 75 & 118 \\
CT & 145 & 132 & 1976 & 64 & 107 \\
MK & 145 & 149 & 1993 & 73 & 116 \\
\midrule
\multicolumn{6}{@{}l}{\emph{Large} (bladder bore 25.4~mm; 43.4~mm of bladder inside each cap)} \\
HB & 200 & 122 & 1966 & 163 & 206 \\
HT & 216 & 127 & 1971 & 149 & 192 \\
CB & 207 & 125 & 1969 & 135 & 178 \\
CT & 208 & 138 & 1982 & 122 & 165 \\
\bottomrule
\multicolumn{6}{@{}l}{Tube: 4~mm outer diameter, 2.5~mm bore.} \\
\end{tabular}
\end{table}

\subsection{Uncertainty Propagation}\label{sec:mc}

The uncertainty of $U$, $E$, and $\eta$ is dominated by rig geometry, namely
the offsets and alignments in \eqref{eq:TBT} and \eqref{eq:Wb}, rather than by
sensor noise. These inputs enter nonlinearly, and most are common to many
trials, so their errors are correlated across actuators. We therefore propagate
uncertainty by Monte Carlo sampling rather than first-order formulas.

Each draw samples every input in Table~\ref{tab:mc_inputs} and recomputes $U$,
$E$, and $\eta$ for all actuators and pressures. An input is sampled once per
draw at the scope it belongs to (all trials, one actuator size, one mounting,
or one trial) and shared within that scope. We use 2000 draws and report the
median and the central 95\% interval. Ratios between actuators are formed
within each draw, so shared errors cancel.

The intervals cover the measurement and geometry uncertainty of the recorded
trials. They do not cover trial-to-trial repeatability or the linear-path
assumption in \eqref{eq:U}.

\begin{table}[t]
\centering
\caption{Monte Carlo inputs. $\mathcal{N}(\mu,\sigma)$: normal; $\mathcal{U}(a,b)$: uniform. Scope: A~=~all trials, S~=~actuator size, M~=~mounting (one actuator series), T~=~trial.}
\label{tab:mc_inputs}
\footnotesize
\setlength{\tabcolsep}{4pt}%
\begin{tabular}{@{}lccc@{}}
\toprule
Input & Small & Large & Scope \\
\midrule
\multicolumn{4}{@{}l}{\emph{Wrench}} \\
Load-cell channel gains & \multicolumn{2}{c}{$\mathcal{N}(1,\,u_{95}/2)$, $u_{95}=1.0$--$1.75\%$} & A \\
Offset $\ell_c$ (mm) & $\mathcal{N}(33.6,\,0.5)^{\dagger}$ & $\mathcal{N}(43.2,\,2.0)$ & S \\
Offset normal to $\ell_c$ (mm) & \multicolumn{2}{c}{$\mathcal{N}(0,\,2)$} & S \\
Rotation about tool axis & \multicolumn{2}{c}{$\mathcal{N}(\mu_M,\,\sigma_M)$, $\sigma_M=0.5$--$1.5^\circ$} & M \\
Rotation about other axes & \multicolumn{2}{c}{$\mathcal{N}(0,\,1^\circ)$ each} & M \\
Averaging window & \multicolumn{2}{c}{start and length resampled} & T \\
\midrule
\multicolumn{4}{@{}l}{\emph{Poses}} \\
Camera length scale & \multicolumn{2}{c}{$\mathcal{U}(0.97,\,1.01)$} & A \\
Camera weighting & \multicolumn{2}{c}{$\mathcal{U}(0,\,1)$} & A \\
Axis depth below marker (mm) & \multicolumn{2}{c}{$\mathcal{N}(35.2,\,1.5)$} & S \\
Lateral axis offset (mm) & \multicolumn{2}{c}{$\mathcal{N}(0,\,0.5)$} & M \\
Deformable length (mm) & \multicolumn{2}{c}{Table~\ref{tab:dimensions} $+\ \mathcal{U}(-3,\,3)$} & M \\
Base-cap share & \multicolumn{2}{c}{$\mathcal{N}(0.71,\,0.06)$} & M \\
\midrule
\multicolumn{4}{@{}l}{\emph{Gas}} \\
CO$_2$ mass (mg) & \multicolumn{2}{c}{$\mathcal{N}(m_{\mathrm{CO_2}},\,2.5)$} & T \\
Temperature $\Theta$ (K) & \multicolumn{2}{c}{$\mathcal{N}(297.0,\,1.0)$} & T \\
Pressure gain & \multicolumn{2}{c}{$\mathcal{U}(0.995,\,1.005)$} & A \\
$P_{\mathrm{atm}}$ (kPa) & \multicolumn{2}{c}{$\mathcal{N}(97.7,\,0.7)$} & A \\
Unmeasured volume (mL) & \multicolumn{2}{c}{$\mathcal{U}(0,\,2)$} & M \\
Bladder roundness, vented & 1 & $\mathcal{U}(0.67,\,1)$ & M \\
Resulting $V_0$ (mL) & 26--27 $\pm$ 1 & 140--147 $\pm$ 17 & M \\
\bottomrule
\end{tabular}
\par\vspace{2pt}
\parbox{\columnwidth}{\footnotesize\raggedright $^{\dagger}$Small HB. The other small actuators were recorded in a separate session and use $\mathcal{N}(35.0,\,0.5)$. Camera weighting: weight between the two cameras' poses. Base-cap share: share of the cap offset at the base cap. Bladder roundness: fraction of the round volume between the caps.}
\end{table}

\section{Results}\label{sec:results}

\begin{figure*}[t]
  \centering
  \vspace*{1.8ex}%
  \begin{overpic}[width=\textwidth]{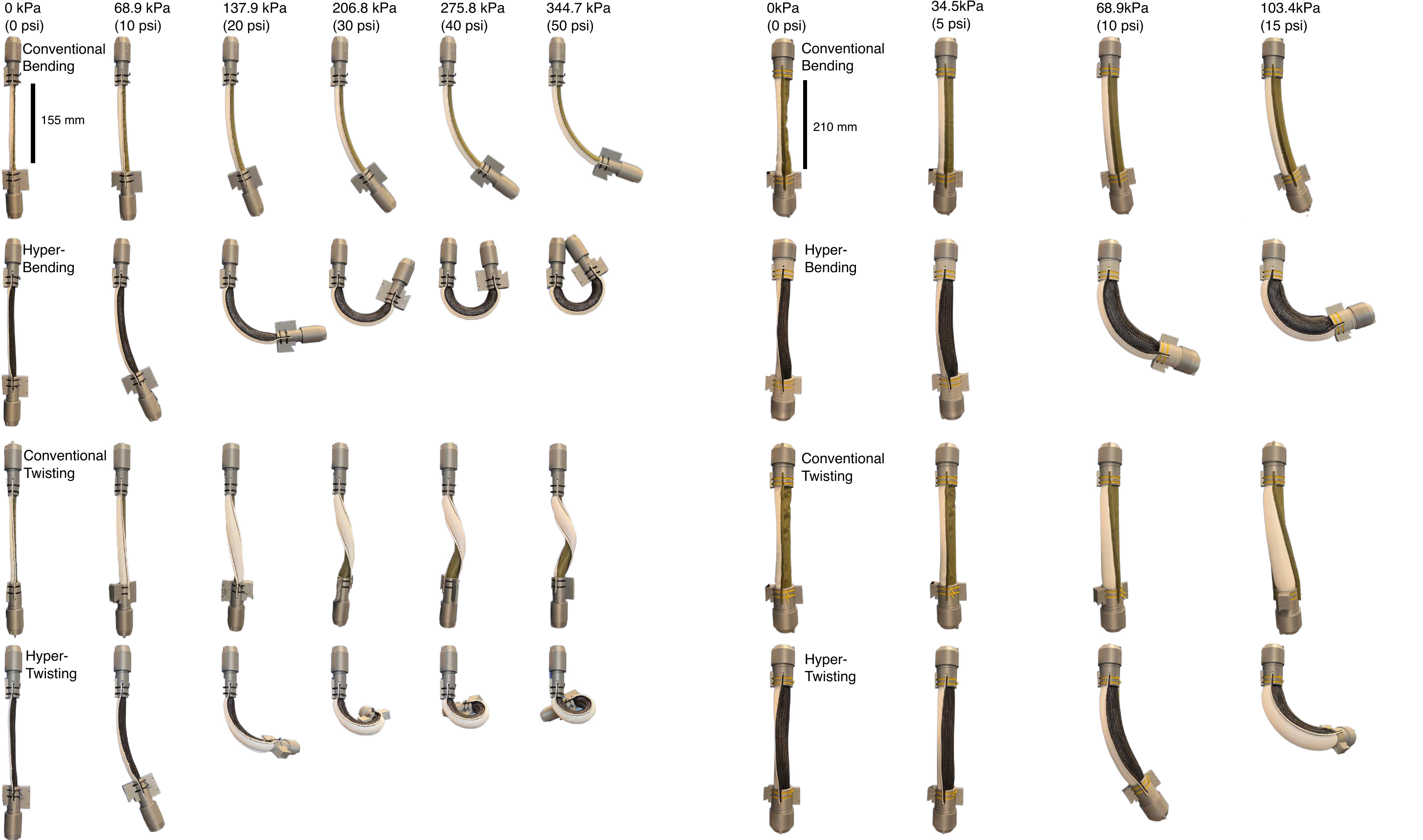}
    \put(0.3,59.9){\panel{a}}
    \put(53.9,59.9){\panel{b}}
  \end{overpic}
  \caption{Free inflation of the small (\textbf{a}) and large (\textbf{b})
  actuators. Each actuator is unrestrained and inflated to the gauge pressure
  shown; rows, top to bottom: conventional bending, hyper-bending, conventional
  twisting, hyper-twisting. These photographs are separate from the trials of
  Sec.~\ref{sec:protocol}, where the actuator is filled while held and then
  released, so its free state is at a lower pressure than the fill. The scale
  differs between \textbf{a} and \textbf{b}.}
  \label{fig:sequence}
\end{figure*}

\begin{figure*}[!t]
  \centering
  \includegraphics[width=\textwidth]{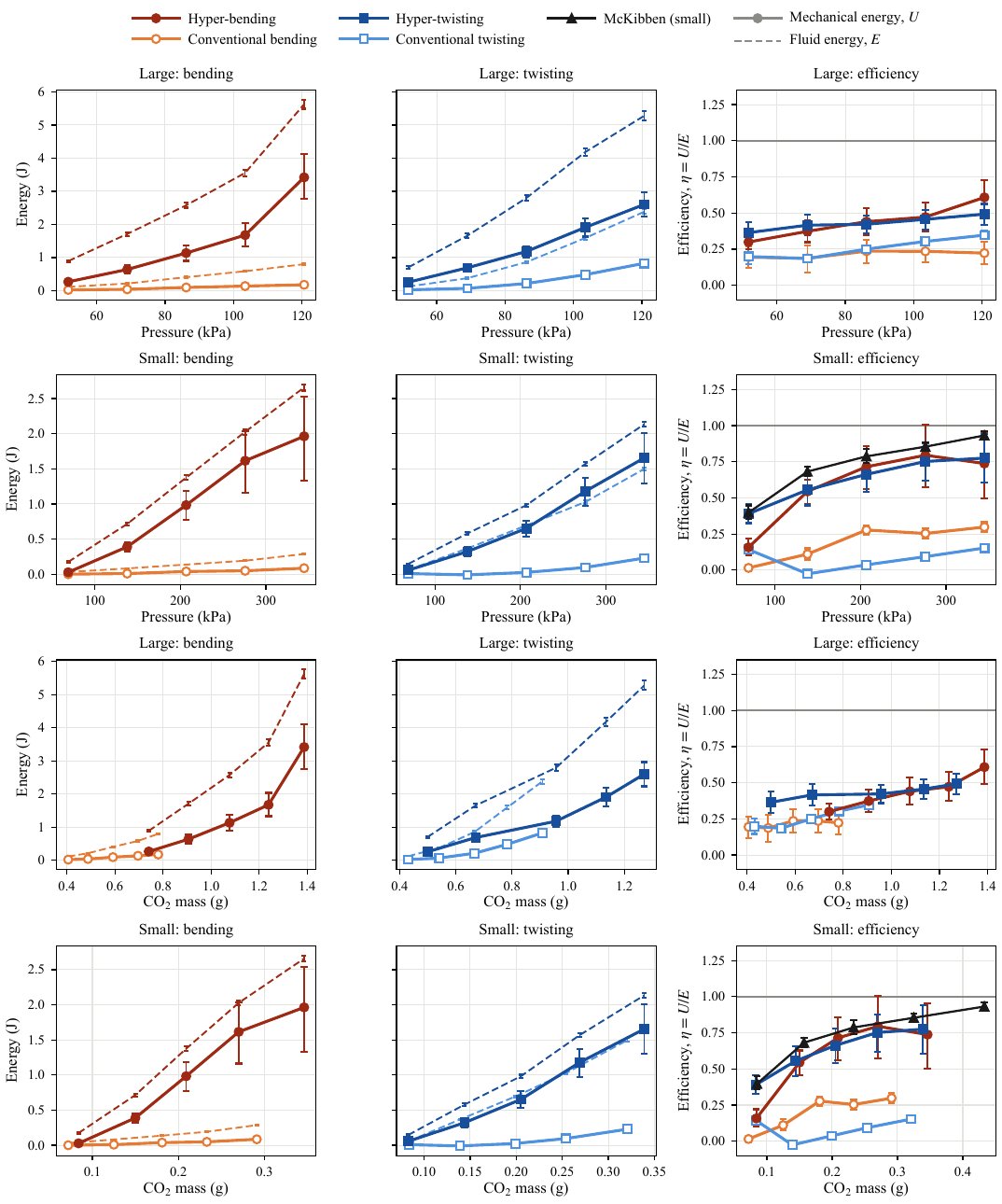}
  \caption{Releasable mechanical energy $U$ (solid), fluid energy $E$ (dashed), and efficiency $\eta$, against gauge pressure (top two rows) and against CO$_2$ mass per inflation (bottom two rows), for the large and small actuators. Left: bending pair. Center: twisting pair. Right: efficiency, with the small McKibben reference. Points are Monte Carlo medians; bars are 95\% intervals.}
  \label{fig:results}
\end{figure*}

Fig.~\ref{fig:sequence} shows the eight bending and twisting actuators inflated
freely, Fig.~\ref{fig:results} the energies and efficiency of all nine
actuators, and Table~\ref{tab:results} the values at the highest pressure. All
values are Monte Carlo medians with 95\% intervals (Sec.~\ref{sec:mc}). Each
condition is a single trial, so the intervals cover measurement and model-input
uncertainty, not repeatability.

\begin{table*}[!t]
\centering
\caption{Values at the highest pressure (345~kPa small, 120.7~kPa large): median [95\% interval]. $N$ is the blocked axial force, positive in tension. Bend and twist are the free-state rotation normal to and about the held axis.}
\label{tab:results}
\begin{tabular}{llcccccc}
\toprule
Size & Actuator & $U$ (J) & $E$ (J) & $\eta$ & $N$ (N) & Bend ($^\circ$) & Twist ($^\circ$) \\
\midrule
Small & MK & \resUSMK{} [\resUciSMK] & \resESMK{} [\resEciSMK] & \resEtaSMK{} [\resEtaciSMK] & \resNSMK & \resBendSMK & \resTwistSMK \\
      & HB & \resUSHB{} [\resUciSHB] & \resESHB{} [\resEciSHB] & \resEtaSHB{} [\resEtaciSHB] & \resNSHB & \resBendSHB & \resTwistSHB \\
      & CB & \resUSNB{} [\resUciSNB] & \resESNB{} [\resEciSNB] & \resEtaSNB{} [\resEtaciSNB] & \resNSNB & \resBendSNB & \resTwistSNB \\
      & HT & \resUSHT{} [\resUciSHT] & \resESHT{} [\resEciSHT] & \resEtaSHT{} [\resEtaciSHT] & \resNSHT & \resBendSHT & \resTwistSHT \\
      & CT & \resUSNT{} [\resUciSNT] & \resESNT{} [\resEciSNT] & \resEtaSNT{} [\resEtaciSNT] & \resNSNT & \resBendSNT & \resTwistSNT \\
\midrule
Large & HB & \resULHB{} [\resUciLHB] & \resELHB{} [\resEciLHB] & \resEtaLHB{} [\resEtaciLHB] & \resNLHB & \resBendLHB & \resTwistLHB \\
      & CB & \resULNB{} [\resUciLNB] & \resELNB{} [\resEciLNB] & \resEtaLNB{} [\resEtaciLNB] & \resNLNB & \resBendLNB & \resTwistLNB \\
      & HT & \resULHT{} [\resUciLHT] & \resELHT{} [\resEciLHT] & \resEtaLHT{} [\resEtaciLHT] & \resNLHT & \resBendLHT & \resTwistLHT \\
      & CT & \resULNT{} [\resUciLNT] & \resELNT{} [\resEciLNT] & \resEtaLNT{} [\resEtaciLNT] & \resNLNT & \resBendLNT & \resTwistLNT \\
\bottomrule
\end{tabular}
\end{table*}

\begin{table}[!t]
\centering
\caption{Hyper-to-conventional ratios at the highest pressure, computed draw by draw: median [95\% interval].}
\label{tab:ratios}
\begin{tabular}{llcc}
\toprule
Size & Pair & $U$ ratio & $\eta$ ratio \\
\midrule
Small & HB/CB & \resRUSB{} [\resRUciSB] & \resREtaSB{} [\resREtaciSB] \\
      & HT/CT & \resRUST{} [\resRUciST] & \resREtaST{} [\resREtaciST] \\
Large & HB/CB & \resRULB{} [\resRUciLB] & \resREtaLB{} [\resREtaciLB] \\
      & HT/CT & \resRULT{} [\resRUciLT] & \resREtaLT{} [\resREtaciLT] \\
\bottomrule
\end{tabular}
\end{table}

\subsection{McKibben Reference}\label{sec:res_mk}

The McKibben actuator stays straight: its free-state rotation is below
$5^\circ$ at every pressure. Its efficiency rises with pressure, from
\resEtaMKmin{} at 69~kPa to \resEtaMKmax{} at 276~kPa and \resEtaSMK{}
[\resEtaciSMK] at 345~kPa. Every interval lies below 1, the value for an ideal
McKibben actuator (Sec.~\ref{sec:mk}).

\subsection{Releasable Energy}\label{sec:res_U}

$U$ increases with pressure for every actuator except the small CT, whose $U$
dips between 69 and 138~kPa (Fig.~\ref{fig:results}, left and center columns).
At the highest pressure the hyper-bending actuators release \resUSHB~J (small)
and \resULHB~J (large), against \resUSNB~J and \resULNB~J for conventional
bending. The hyper-twisting actuators release \resUSHT~J and \resULHT~J,
against \resUSNT~J and \resULNT~J for conventional twisting.
Table~\ref{tab:ratios} gives the hyper-to-conventional ratios, computed draw by
draw so that shared uncertainties cancel. The interval of the $U$ ratio
excludes 1 at every pressure where the ratio is defined. It is undefined for
small CB at 69~kPa and small CT at 138~kPa, where $U$ of the conventional
actuator is zero within its interval (CB) or slightly negative (CT). The hyper
actuators also release more energy at equal CO$_2$ mass
(Fig.~\ref{fig:results}, bottom two rows).

In the held state every hyper actuator pulls its ends together ($N > 0$), as
the McKibben actuator does, while every conventional actuator pushes them apart
($N < 0$); this holds at all pressures.

\subsection{Deformation}\label{sec:res_def}

Table~\ref{tab:results} resolves the free-state rotation
$\boldsymbol{\phi}_{\mathrm{f}}$ into twist about the held axis $\mathbf{a}$
and bend normal to it. The hyper-bending actuators bend \resBendSHB$^\circ$
(small) and \resBendLHB$^\circ$ (large), against \resBendSNB$^\circ$ and
\resBendLNB$^\circ$ for conventional bending (Fig.~\ref{fig:sequence}).

As expected from the design (Sec.~\ref{sec:principle}), the hyper-twisting
actuators do not twist more than the conventional ones, and the large one
twists about half as much: \resTwistSHT$^\circ$ against \resTwistSNT$^\circ$
(small) and \resTwistLHT$^\circ$ against \resTwistLNT$^\circ$ (large). They
also bend, by \resBendSHT$^\circ$ and \resBendLHT$^\circ$, so they curl into a
short helical arc; the conventional twisting actuators stay nearly straight.
The moment--twist term of \eqref{eq:U}, $\tfrac12
M_t\,(\boldsymbol{\phi}_{\mathrm{f}}\cdot\mathbf{a})$, is \resUtSHT~J against
\resUtSNT~J (small) and \resUtLHT~J against \resUtLNT~J (large), a ratio of
\resRUtST{} [\resRUtciST] and \resRUtLT{} [\resRUtciLT]. A lateral shift of the
reference line changes this term only through the transverse force. The rest of
the gain in $U$ for the hyper-twisting actuators comes from bending and
contraction.

\subsection{Efficiency}\label{sec:res_eta}

At the highest pressure the small hyper actuators reach $\eta = \resEtaSHB$
(HB) and \resEtaSHT{} (HT), against \resEtaSNB{} (CB) and \resEtaSNT{} (CT).
The large actuators reach \resEtaLHB{} and \resEtaLHT, against \resEtaLNB{} and
\resEtaLNT{} (Fig.~\ref{fig:results}, right column). The $\eta$ ratio in
Table~\ref{tab:ratios} excludes 1 for all four pairs; the gain is smallest for
the large twisting pair. At 345~kPa the efficiencies of the small hyper
actuators are \resREtaMKHB{} [\resREtaMKciHB] (HB) and \resREtaMKHT{}
[\resREtaMKciHT] (HT) of the McKibben value, and neither can be distinguished
from it.

\section{Discussion}
\subsection{Work Capacity}\label{sec:disc_work}

The McKibben-type braid raised the releasable energy of both fabric actuators
at every pressure and in both sizes: by \resRUSB$\times$ (small) and
\resRULB$\times$ (large) in bending, and by \resRUST$\times$ and
\resRULT$\times$ in twisting, at the highest pressure. The blocked wrench shows
the origin of the gain. The braided actuators pull their ends together as a
McKibben actuator does, whereas the conventional actuators push them apart.
This is consistent with the intended mechanism: the braid contracts, the
opposing elastic layer extends, and the actuator delivers work through
contraction as well as rotation.

For twisting, the gain is not in the twist itself, as the design implies: the
twist comes from the knit layer, and the braid adds contraction. The
hyper-twisting actuators do not twist more than the conventional ones, and
their moment--twist energy is only about \resRUtST{} times larger; the rest
comes from the added bending and contraction of a helical free shape.

The braided actuators also convert more of the available fluid energy in all
four pairs, and at 345~kPa the small ones approach the McKibben reference.

\subsection{Energy Framework}\label{sec:disc_framework}

The strain-screw difference gives one definition of releasable energy for
contracting, bending, and twisting actuators, from two end poses and one
blocked wrench. It uses all six components of motion and wrench and reduces to
the force--contraction area for a McKibben actuator. The McKibben efficiency
rises toward 1 with pressure (Sec.~\ref{sec:res_mk}), which is consistent with
pairing $U$ with $E$. The framework is not model-free: it replaces
the actuator with a constant-strain rod and assumes a linear release path
(Sec.~\ref{sec:assumptions}).

Table~\ref{tab:prior} compares the method with the closest prior approaches. To
our knowledge, none pairs a measured six-axis blocked wrench with the
deformation to give work and efficiency for contracting, bending, and twisting
actuators. The efficiencies are not of one kind: those of Chou and Hannaford
and of Meller \emph{et al.} charge the actuator for the fluid supplied to fill
it and to contract at constant pressure and, for a gas, for its compression,
whereas ours is the efficiency of the release alone, at fixed gas mass.

\begin{table}[t]
\centering
\caption{Closest prior approaches to the output and energetics of pneumatic actuators, and the present method.}
\label{tab:prior}
\footnotesize
\setlength{\tabcolsep}{2.5pt}
\renewcommand{\arraystretch}{1.25}
\begin{tabular}{
    >{\raggedright\arraybackslash}p{0.21\columnwidth}
    >{\raggedright\arraybackslash}p{0.17\columnwidth}
    >{\raggedright\arraybackslash}p{0.26\columnwidth}
    >{\raggedright\arraybackslash}p{0.28\columnwidth}
}
\toprule
\textbf{Work} & \textbf{Motion} & \textbf{Mechanical output} & \textbf{Fluid energy, efficiency} \\
\midrule
Chou and Hannaford \cite{ChouHannaford1996}
& Contraction
& Axial force from a virtual-work model
& Supply energy: compressor work over a simulated cycle; cycle efficiency 0.20--0.49 \\
\addlinespace[4pt]%
Meller \emph{et al.} \cite{meller2014reconsidering}
& Contraction
& Work, from the measured tension over the stroke
& Supply energy: fluid delivered to fill and to contract at constant pressure, measured hydraulically; pneumatic computed \\
\addlinespace[4pt]
Nesler \emph{et al.} \cite{nesler2018initial}
& Joint bending
& Torque from a volume model
& Expansion work of a sealed gas volume, inferred from the angle; compared with the output work, no efficiency \\
\addlinespace[4pt]
Bruder \emph{et al.} \cite{bruder2018force}
& Extension, twist
& Axial force and moment from a power balance
& Not reported \\
\addlinespace[4pt]
Rupert \emph{et al.} \cite{rupert2021performance}
& Bending, one plane
& Static torque
& Stored gas energy; torque per energy (N$\cdot$m/J) \\
\midrule
This work
& Contraction, bending, twisting
& Work, from a six-axis blocked wrench and the strain-screw difference
& Expansion work of the enclosed gas over the release, from measured mass and pressures; release efficiency \\
\bottomrule
\end{tabular}
\end{table}

\subsection{Hyper-Motion Actuator Applications}

The design philosophy of the proposed hyper-bending actuator is conceptually
related to prior work on pneumatic interference actuators, which demonstrated
that structural interaction and geometric constraint can significantly enhance
mechanical output without increasing operating pressure
\cite{nesler2018initial}. Like the interference actuator, which produces joint
torque from the self-intersection of a fabric balloon, the present actuators
obey the same pressure--volume energy balance (Sec.~\ref{sec:mk}), with an
elastic layer added.

The hyper-motion actuator demonstrated in this study is well suited for
applications that require both large mechanical output and articulated motion
under constrained pressure limits. In wearable robotics, where safety, comfort,
and compliance are critical, the ability to significantly increase mechanical
work without increasing operating pressure is particularly advantageous.
Potential applications include assistive exosuits for joint support,
rehabilitation devices that require high work output during cyclic motion, and
soft robotic manipulators that must generate meaningful interaction forces
while maintaining safe human contact. Beyond wearables, the hyper-bending
design may also benefit soft robotic grippers, continuum arms, and adaptive
structures where bending-dominated motion and energy efficiency are essential.
The modular nature of the outer sleeve design further enables tuning of motion
characteristics for task-specific requirements.

\subsection{Limitations}

First, each actuator and pressure was measured once, so repeatability and
specimen-to-specimen variation are not quantified; the reported intervals cover
measurement and model inputs only. Second, $U$ rests on the uniform-strain rod
and the linear release path. The factor $\tfrac12$ was not checked at
intermediate loads, and a different path shape would scale $U$ and $\eta$.
Third, the load-cell frame was not measured on the rig; it was set from the
data, in part from the McKibben actuator that also serves as the efficiency
reference (Sec.~\ref{sec:wrench_meas}). Fourth, the system volume $V_0$ is
computed from measured dimensions, but the vented shape of the large bladders
was not confirmed. Fifth, the pressure decay while the actuator is held is not
modeled. Sixth, $E$ assumes an isothermal ideal gas and excludes elastic energy
stored in the bladder and sleeve. Finally, only static states were measured;
dynamic performance, fatigue, and durability of the braid--fabric interface
were not studied. Future work will measure the release path under partial
constraint, repeat trials across specimens, and evaluate the actuators in
wearable devices.

\section{Conclusion}\label{sec:conclusion}

Replacing the strain-limiting layer of a fabric actuator with a McKibben-type
braid increases its work capacity. Under a strain-screw energy framework that
defines releasable energy and efficiency from end poses, a blocked wrench, and
gas measurements, the braided actuators released \resRULB--\resRUSB{} times the
energy of conventional bending actuators and \resRULT--\resRUST{} times that of
conventional twisting actuators at the highest pressure, with higher efficiency
in all four pairs. The gain comes from contraction added by the braid, which
for the twisting actuators appears mainly as a helical shape rather than as
more twist.

\section*{Use of Generative AI} Claude Code (Anthropic; Claude Opus 5, Claude
Opus 5.5, Claude Fable 5.2, and Claude Haiku 5.5) was the primary AI tool, used
to help write, run, and debug the analysis code, to search the literature, and
to edit text. ChatGPT
(OpenAI; GPT-5.6) was used occasionally to discuss mathematical and
conceptual background. The authors reviewed all outputs, checked all citations,
and take full responsibility for the content.

\section*{Conflicts of Interest}
T.L. and J.R. are inventors on a pending patent application related to the
actuators described in this work (U.S. Application No.~19/310,482, published as
US~2026/0054377~A1), assigned to The Regents of the University of California.

\bibliographystyle{IEEEtran}
\bibliography{citations}

\begin{thebibliography}{10}
\providecommand{\url}[1]{#1}
\csname url@samestyle\endcsname
\providecommand{\newblock}{\relax}
\providecommand{\bibinfo}[2]{#2}
\providecommand{\BIBentrySTDinterwordspacing}{\spaceskip=0pt\relax}
\providecommand{\BIBentryALTinterwordstretchfactor}{4}
\providecommand{\BIBentryALTinterwordspacing}{\spaceskip=\fontdimen2\font plus
\BIBentryALTinterwordstretchfactor\fontdimen3\font minus \fontdimen4\font\relax}
\providecommand{\BIBforeignlanguage}[2]{{%
\expandafter\ifx\csname l@#1\endcsname\relax
\typeout{** WARNING: IEEEtran.bst: No hyphenation pattern has been}%
\typeout{** loaded for the language `#1'. Using the pattern for}%
\typeout{** the default language instead.}%
\else
\language=\csname l@#1\endcsname
\fi
#2}}
\providecommand{\BIBdecl}{\relax}
\BIBdecl

\bibitem{connolly2015mechanical}
F.~Connolly, P.~Polygerinos, C.~J. Walsh, and K.~Bertoldi, ``Mechanical programming of soft actuators by varying fiber angle,'' \emph{Soft Robotics}, vol.~2, no.~1, pp. 26--32, 2015.

\bibitem{yang2016buckling}
D.~Yang, M.~S. Verma, J.-H. So, B.~Mosadegh, C.~Keplinger, B.~Lee, F.~Khashai, E.~Lossner, Z.~Suo, and G.~M. Whitesides, ``Buckling pneumatic linear actuators inspired by muscle,'' \emph{Advanced Materials Technologies}, vol.~1, p. 1600055, 2016.

\bibitem{realmuto2019robotic}
J.~Realmuto and T.~Sanger, ``A robotic forearm orthosis using soft fabric-based helical actuators,'' in \emph{2019 2nd IEEE International Conference on Soft Robotics (RoboSoft)}.\hskip 1em plus 0.5em minus 0.4em\relax IEEE, 2019, pp. 591--596.

\bibitem{elmoughni2021machine}
H.~M. Elmoughni, A.~F. Yilmaz, K.~Ozlem, F.~Khalilbayli, L.~Cappello, A.~Tuncay~Atalay, G.~Ince, and O.~Atalay, ``Machine-knitted seamless pneumatic actuators for soft robotics: design, fabrication, and characterization,'' \emph{Actuators}, vol.~10, no.~5, p.~94, 2021.

\bibitem{trimmer2013soft}
B.~Trimmer, ``Soft robots,'' \emph{Current Biology}, vol.~23, no.~15, pp. R639--R641, 2013.

\bibitem{rus2015design}
D.~Rus and M.~T. Tolley, ``Design, fabrication and control of soft robots,'' \emph{Nature}, vol. 521, no. 7553, pp. 467--475, 2015.

\bibitem{realmuto2022assisting}
J.~Realmuto and T.~D. Sanger, ``Assisting forearm function in children with movement disorders via a soft wearable robot with equilibrium-point control,'' \emph{Frontiers in Robotics and AI}, vol.~9, p. 877041, 2022.

\bibitem{torricelli2020benchmarking}
D.~Torricelli, C.~Rodriguez-Guerrero, J.~F. Veneman, S.~Crea, K.~Briem, B.~Lenggenhager, and P.~Beckerle, ``Benchmarking wearable robots: challenges and recommendations from functional, user experience, and methodological perspectives,'' \emph{Frontiers in Robotics and AI}, vol.~7, p. 561774, 2020.

\bibitem{boyraz2018overview}
P.~Boyraz, G.~Runge, and A.~Raatz, ``An overview of novel actuators for soft robotics,'' \emph{Actuators}, vol.~7, no.~3, p.~48, 2018.

\bibitem{s22124532}
\BIBentryALTinterwordspacing
Y.~Zhu, K.~Feng, C.~Hua, X.~Wang, Z.~Hu, H.~Wang, and H.~Su, ``Model analysis and experimental investigation of soft pneumatic manipulator for fruit grasping,'' \emph{Sensors}, vol.~22, no.~12, 2022. [Online]. Available: \url{https://www.mdpi.com/1424-8220/22/12/4532}
\BIBentrySTDinterwordspacing

\bibitem{LIU2026117326}
\BIBentryALTinterwordspacing
J.~Liu, Q.~Cheng, T.~Sun, Z.~Liu, J.~Xu, and Y.~Wang, ``Design, fabrication, and measurement of pneumatic soft actuators: A review,'' \emph{Sensors and Actuators A: Physical}, vol. 398, p. 117326, 2026. [Online]. Available: \url{https://www.sciencedirect.com/science/article/pii/S092442472501132X}
\BIBentrySTDinterwordspacing

\bibitem{renda2018dynamic}
F.~Renda, F.~Boyer, J.~Dias, and L.~Seneviratne, ``Discrete {C}osserat approach for multisection soft manipulator dynamics,'' \emph{IEEE Transactions on Robotics}, vol.~34, no.~6, pp. 1518--1533, 2018.

\bibitem{trivedi2008soft}
D.~Trivedi, C.~D. Rahn, W.~M. Kier, and I.~D. Walker, ``Soft robotics: Biological inspiration, state of the art, and future research,'' \emph{Applied Bionics and Biomechanics}, vol.~5, no.~3, pp. 99--117, 2008.

\bibitem{nesler2018initial}
C.~R. Nesler, T.~A. Swift, and E.~J. Rouse, ``Initial design and experimental evaluation of a pneumatic interference actuator,'' \emph{Soft Robotics}, vol.~5, no.~2, pp. 138--148, 2018.

\bibitem{bishopmoser2013force}
J.~Bishop-Moser, G.~Krishnan, and S.~Kota, ``Force and moment generation of fiber-reinforced pneumatic soft actuators,'' in \emph{2013 IEEE/RSJ International Conference on Intelligent Robots and Systems}, 2013, pp. 4460--4465.

\bibitem{bruder2018force}
D.~Bruder, A.~Sedal, R.~Vasudevan, and C.~D. Remy, ``Force generation by parallel combinations of fiber-reinforced fluid-driven actuators,'' \emph{IEEE Robotics and Automation Letters}, vol.~3, no.~4, pp. 3999--4006, 2018.

\bibitem{meller2014reconsidering}
M.~A. Meller, M.~Bryant, and E.~Garcia, ``Reconsidering the {McKibben} muscle: Energetics, operating fluid, and bladder material,'' \emph{Journal of Intelligent Material Systems and Structures}, vol.~25, no.~18, pp. 2276--2293, 2014.

\bibitem{8665323}
I.~S. Godage, Y.~Chen, K.~C. Galloway, E.~Templeton, B.~Rife, and I.~D. Walker, ``Real-time dynamic models for soft bending actuators,'' in \emph{2018 IEEE International Conference on Robotics and Biomimetics (ROBIO)}, 2018, pp. 1310--1315.

\bibitem{YANG2019526}
C.~Yang, R.~Kang, D.~T. Branson, L.~Chen, and J.~S. Dai, ``Kinematics and statics of eccentric soft bending actuators with external payloads,'' \emph{Mechanism and Machine Theory}, vol. 139, pp. 526--541, 2019.

\bibitem{rupert2021performance}
L.~Rupert, B.~O. Saunders, and M.~D. Killpack, ``Performance metrics for fluidic soft robot rotational actuators,'' \emph{Frontiers in Robotics and AI}, vol.~8, p. 632835, 2021.

\bibitem{simatos2025introducing}
O.~Simatos and P.~Polygerinos, ``Introducing dimensional analysis on soft inflatable fabric actuators,'' \emph{Advanced Intelligent Systems}, vol.~7, no.~12, p. e202500400, 2025.

\bibitem{sepehri2024soft}
A.~Sepehri, S.~Ward, M.~T. Tolley, and T.~K. Morimoto, ``A soft robotic wrist orthosis using textile pneumatic actuators for passive rehabilitation,'' in \emph{2024 IEEE 7th International Conference on Soft Robotics (RoboSoft)}.\hskip 1em plus 0.5em minus 0.4em\relax IEEE, 2024, pp. 284--290.

\bibitem{zuo2025umarm}
R.~Zuo, D.~H. Han, R.~Li, S.~Jamal, and D.~Bruder, ``Umarm: Untethered, modular, portable, soft pneumatic arm,'' \emph{arXiv preprint arXiv:2505.11476}, 2025.

\bibitem{xavier2022soft}
M.~S. Xavier, C.~D. Tawk, A.~Zolfagharian, J.~Pinskier, D.~Howard, T.~Young, J.~Lai, S.~M. Harrison, Y.~K. Yong, M.~Bodaghi \emph{et~al.}, ``Soft pneumatic actuators: A review of design, fabrication, modeling, sensing, control and applications,'' \emph{IEEE Access}, vol.~10, pp. 59\,442--59\,485, 2022.

\bibitem{cappello2018exploiting}
L.~Cappello, K.~C. Galloway, S.~Sanan, D.~A. Wagner, R.~Granberry, S.~Engelhardt, F.~L. Haufe, J.~D. Peisner, and C.~J. Walsh, ``Exploiting textile mechanical anisotropy for fabric-based pneumatic actuators,'' \emph{Soft Robotics}, vol.~5, no.~5, pp. 662--674, 2018.

\bibitem{quevedo2023design}
D.~Quevedo-Moreno and E.~T. Roche, ``Design and modeling of fabric-shelled pneumatic bending soft actuators,'' \emph{IEEE Robotics and Automation Letters}, vol.~8, no.~6, pp. 3110--3117, 2023.

\bibitem{natividad2017hybrid}
R.~F. Natividad, M.~R. Del~Rosario, P.~C. Chen, and C.-H. Yeow, ``A hybrid plastic-fabric soft bending actuator with reconfigurable bending profiles,'' in \emph{2017 IEEE international conference on robotics and automation (ICRA)}.\hskip 1em plus 0.5em minus 0.4em\relax IEEE, 2017, pp. 6700--6705.

\bibitem{kalita2022pamreview}
B.~Kalita, A.~Leonessa, and S.~K. Dwivedy, ``A review on the development of pneumatic artificial muscle actuators: Force model and application,'' \emph{Actuators}, vol.~11, no.~10, p. 288, 2022.

\bibitem{ilievski2011soft}
F.~Ilievski, A.~D. Mazzeo, R.~F. Shepherd, X.~Chen, and G.~M. Whitesides, ``Soft robotics for chemists,'' \emph{Angewandte Chemie International Edition}, vol.~50, no.~8, pp. 1890--1895, 2011.

\bibitem{liu2024modular}
T.~Liu, T.~Abrar, and J.~Realmuto, ``Modular and reconfigurable body mounted soft robots,'' in \emph{2024 IEEE 7th International Conference on Soft Robotics (RoboSoft)}.\hskip 1em plus 0.5em minus 0.4em\relax IEEE, 2024, pp. 145--150.

\bibitem{ChouHannaford1996}
\BIBentryALTinterwordspacing
C.~P. Chou and B.~Hannaford, ``Measurement and modeling of {McKibben} pneumatic artificial muscles,'' \emph{IEEE Transactions on Robotics and Automation}, vol.~12, no.~1, pp. 90--102, 1996. [Online]. Available: \url{https://ieeexplore.ieee.org/document/481753}
\BIBentrySTDinterwordspacing

\bibitem{Tondu2012}
\BIBentryALTinterwordspacing
B.~Tondu, ``Modelling of the {McKibben} artificial muscle: A review,'' \emph{Journal of Intelligent Material Systems and Structures}, vol.~23, no.~3, pp. 225--253, 2012. [Online]. Available: \url{https://journals.sagepub.com/doi/10.1177/1045389X11435435}
\BIBentrySTDinterwordspacing

\bibitem{lynch2017modern}
K.~M. Lynch and F.~C. Park, \emph{Modern Robotics: Mechanics, Planning, and Control}.\hskip 1em plus 0.5em minus 0.4em\relax Cambridge: Cambridge University Press, 2017.

\end{thebibliography}

\end{document}